\documentclass[11pt]{article}

\usepackage[T1]{fontenc}
\usepackage[utf8]{inputenc}
\usepackage[margin=1in]{geometry}
\usepackage{amsmath,amssymb}
\usepackage{graphicx}
\usepackage{booktabs}
\usepackage[labelfont=bf,labelsep=space]{caption}
\usepackage[hidelinks]{hyperref}
\hypersetup{
  pdftitle={SUPACODER: A Biren GPU Kernel Agent with Execution-Feedback Reinforcement Learning},
  pdfauthor={Yuanqing Liu, Liucheng Duan}
}

\title{SUPACODER: A Biren GPU Kernel Agent with Execution-Feedback Reinforcement Learning}

\author{Yuanqing Liu$^{\dagger}$, Liucheng Duan$^{\dagger,*}$\\[2pt]
Biren Technology, Shanghai, China\\[2pt]
$^{*}$E-mail: \href{mailto:aduan@birentech.com}{aduan@birentech.com}\\
$^{\dagger}$These authors contributed equally to this work.}

\date{}

\begin{document}

\maketitle

\begin{abstract}
Large language models have achieved remarkable progress in CUDA and Triton GPU kernel generation. Extending this capability to specialized programming environments requires backend-specific training data and execution validation. We present SUPACODER, a GPU kernel generation agent trained with hardware execution feedback for the T-Mode programming model of BIRENSUPA. To facilitate model training and evaluation, we build a dataset of 4000 standardized T-Mode kernel tasks derived from production-grade Biren GPU acceleration libraries. Each task includes an independent reference implementation, a compilation and execution evaluator, and mutation tests to validate the evaluator's ability to filter invalid implementations. Built upon the Qwen3.8-27B model, we first apply supervised fine-tuning to teach the model the SUPA programming paradigm, followed by execution-feedback reinforcement learning using Group Relative Policy Optimization to yield SUPACODER. Evaluated on 160 test tasks, SUPACODER increases the compilation pass rate from 20.63\% to 74.38\% and the correctness rate from 5.00\% to 46.25\% relative to the base model.
\end{abstract}

\section{Introduction}

Large language models (LLMs) have been widely adopted to generate and optimize GPU kernels [1--3]. Unlike generic code generation, a GPU kernel candidate must simultaneously comply with the target device's programming model, host-device interface conventions, compilation and linkage constraints, and numerical semantics. GPU kernel generation thus demands an end-to-end evaluation pipeline covering candidate generation, compilation, execution, and numerical validation. KernelBench [4], TritonBench [5], and CUDABench [6] are prominent benchmarks built upon this execution-validation paradigm.

Existing research on GPU kernel generation predominantly targets CUDA, Triton, and their ecosystems, establishing a workflow grounded in reference implementations, target toolchains, and real hardware execution validation [7]. Prior works further augment this paradigm with iterative candidate search, hardware feedback, and reinforcement learning [8--10]. Although these studies have established effective approaches to kernel synthesis guided by execution feedback, applying them to specialized GPU platforms is not straightforward. Each platform introduces its own programming interfaces, memory layouts, and execution requirements, which must be explicitly considered during model adaptation.

Recent studies have extended GPU kernel generation beyond CUDA by investigating execution-verified training corpora, reusable experience repositories, and evolutionary strategies that adapt their behavior across different development stages [2, 11]. To the best of our knowledge, no prior public work has systematically investigated parameter updates that leverage native T-Mode tasks to learn the interfaces, data layouts, and tensor-access constraints specific to BIRENSUPA (hereinafter referred to as SUPA).

The SUPA environment provides a practical setting for studying kernel generation on specialized GPU architectures. In T-Mode, a kernel is launched through the \emph{\_\_global\_mega\_\_} entry point, while parallel execution across multiple cores is coordinated through Streaming Processing Core (SPC)-level scheduling. This execution model differs from the conventional CUDA workflow in several aspects, including compilation requirements, thread arrangement, and data-access behavior. Consequently, a generated kernel is considered valid only when it satisfies the SUPA compilation requirements, conforms to the host-device interface, and produces numerically correct results for different input configurations and boundary cases.

To address the requirements of this programming environment, we develop SUPACODER, which combines SUPA-specific training tasks, parameter-efficient supervised fine-tuning (SFT), and feedback collected from actual GPU execution. The training corpus is assembled from production operators in Biren's GPU acceleration libraries, including suDNN, suBLAS, and suFFT, and converted into standardized kernel-generation tasks. During training, SFT is first used to familiarize the model with SUPA syntax, kernel structures, and interface requirements. Reinforcement learning (RL) is subsequently performed using signals obtained from parsing, compilation, runtime execution, and numerical validation on Biren hardware [12].

Our main contributions are summarized as follows:
\begin{enumerate}
  \item A systematic pipeline for constructing SUPA kernel training data. The pipeline transforms production-level SUPA implementations into standardized tasks through task normalization, independent correctness verification, and hardware-based screening. The resulting dataset represents a range of application scenarios, including large language models, autonomous driving, scientific computing, financial analytics, video processing, and machine translation.
  \item A staged hardware-validated SFT-RL training paradigm with multi-stage execution feedback. We integrate supervised fine-tuning with parsing, compilation, runtime execution and numerical correctness checks to enable checkpoint selection, reward computation and policy updates.
  \item SUPACODER: an end-to-end SUPA kernel generation agent. Implemented on top of Qwen3.8-27B, the system brings together task preparation, hardware-based candidate assessment, and SFT-RL optimization in a unified kernel-generation workflow. Its performance is examined using held-out tasks, with particular attention to compilation success and numerical correctness.
\end{enumerate}

\section{Related work}

We review prior studies from three perspectives: benchmark and dataset development based on execution verification, model adaptation using feedback from actual kernel execution, and approaches that rely on external knowledge storage and test-time candidate evolution.

\subsection{Execution-validated dataset and benchmark}

Reliable evaluation is essential for assessing generated GPU kernels. KernelBench [4] evaluates PyTorch operators, TritonBench [5] focuses on PyTorch-to-Triton translation, while CUDABench [6] studies natural-language-to-CUDA generation. These benchmarks use reference implementations, target toolchains, and actual execution to assess compilation, correctness, and performance. AMDKernelVault [2] constructs execution-validated datasets for AMD HIP/Triton using production ROCm libraries and existing kernels, combining toolchain feedback with SFT and RL. Its results highlight the value of native backend code and hardware-based validation for specialized kernel models. However, existing benchmarks mainly cover CUDA, Triton, and HIP environments. For specialized GPU backends, differences in programming interfaces and tensor layouts require tailored task normalization, semantic separation, and hardware-based filtering.

\subsection{Execution-feedback parameter updates}

For specialized GPU environments, supervised fine-tuning (SFT) helps models learn backend-specific interfaces and coding patterns. Parameter-efficient methods such as LoRA [13] support adaptation, while reinforcement learning (RL) uses execution feedback to improve kernel generation and correctness. Several studies explore these methods in CUDA and Triton. Kevin [1] uses multi-turn RL to guide kernel repair through compilation and execution results. CUDA-L1 [8] applies contrastive RL to kernel optimization, while CUDA-Agent [9] uses an agent-based training process. Dr. Kernel [10] examines reward design and performance feedback in multi-turn GRPO. DRTriton [3] combines synthetic data with curriculum-based RL, separating correctness and speed rewards. Although these methods differ in training strategies and feedback, they share the goal of improving kernel generation. SFT provides backend knowledge, while RL further optimizes generation through execution feedback.

\subsection{External memory and test-time evolution}

Another line of research focuses on improving specialized code generation without modifying the underlying model weights. These approaches make use of external knowledge, stored execution experience, or iterative candidate refinement. FunSearch [14] integrates language models with program search. CAKE [15] uses compiler feedback, hardware-related information, and typed intermediate representations to guide the evolution of generated candidates. EvoKernel [16] retrieves initial implementations and previously observed optimization experience through value-based memory selection. SAGE [11] evaluates the usefulness of stored experience using Adoption-Traced Utility (ATU) and applies Utility-Gated Consolidation (UGC) to retain reusable knowledge. AgenticCANN [17] adopts hierarchical knowledge structures and stage-dependent evolution strategies to improve the compilability of Ascend C operators.

The main advantage of external memory is that newly obtained experience can be reused directly without retraining the model. This property is useful when backend knowledge changes frequently. However, the effectiveness of such methods depends on the relevance of retrieved information, the available context length, and the computational resources allocated during inference. Parameter-based adaptation follows a different approach: backend-specific knowledge is incorporated into the model itself, which may be more suitable when the programming environment and task distribution remain relatively stable.

AMDKernelVault [2] and CUDA-Agent [9] are representative examples of parameter-based adaptation, targeting AMD GPU kernels through verified HIP/Triton data and CUDA kernel optimization through agentic reinforcement learning, respectively. SUPACODER differs in that its target is the native T-Mode programming environment of SUPA. The execution procedure, tensor-access conventions, and host-device interface requirements of this environment call for a dedicated task-construction and validation process. Accordingly, our framework combines T-Mode examples obtained from production libraries, independent correctness references, mutation-based evaluator verification, and execution feedback from Biren GPUs. Model performance is assessed primarily through compilation success and numerical correctness.

\section{Methodology}

\textbf{Figure 1} outlines the overall workflow of SUPACODER, which is composed of task preparation, supervised fine-tuning, and reinforcement learning driven by execution feedback. The first stage converts operators collected from production Biren GPU libraries into standardized SUPA tasks. Each task is packaged with its corresponding prompt, reference kernel, independent correctness implementation, and evaluation tools. Generated candidates are then examined through a sequence of checks covering code parsing, compilation, execution, and numerical output validation.

For supervised fine-tuning, each training example pairs a task description with its corresponding reference SUPA implementation. The original model parameters remain fixed during this stage, while the LoRA components are optimized. As shown in Figure 1, the checkpoint for subsequent RL training is determined by considering both the cross-entropy loss on the checkpoint-evaluation set and the results of hardware-based testing. The latter includes the compilation status and numerical correctness of generated kernels.

During reinforcement learning, the model generates several kernel candidates for a given task using the supplied prompt and host-device interface specification. Each candidate is passed through the hardware evaluation pipeline, which checks its format, compiles the implementation, executes the resulting kernel, and compares its output with the reference result. Feedback from these stages is converted into a structured reward signal. GRPO [12] then updates the policy by comparing the rewards obtained by candidates belonging to the same task. The optimization incorporates a clipped objective and Kullback-Leibler (KL) regularization, with updates applied to the LoRA parameters. Multiple checkpoints are retained during training, and their execution results are used to identify the final policy. SUPACODER consists of the original base model together with the selected LoRA adapter.

\begin{figure}[htbp]
  \centering
  \includegraphics[width=0.9\linewidth]{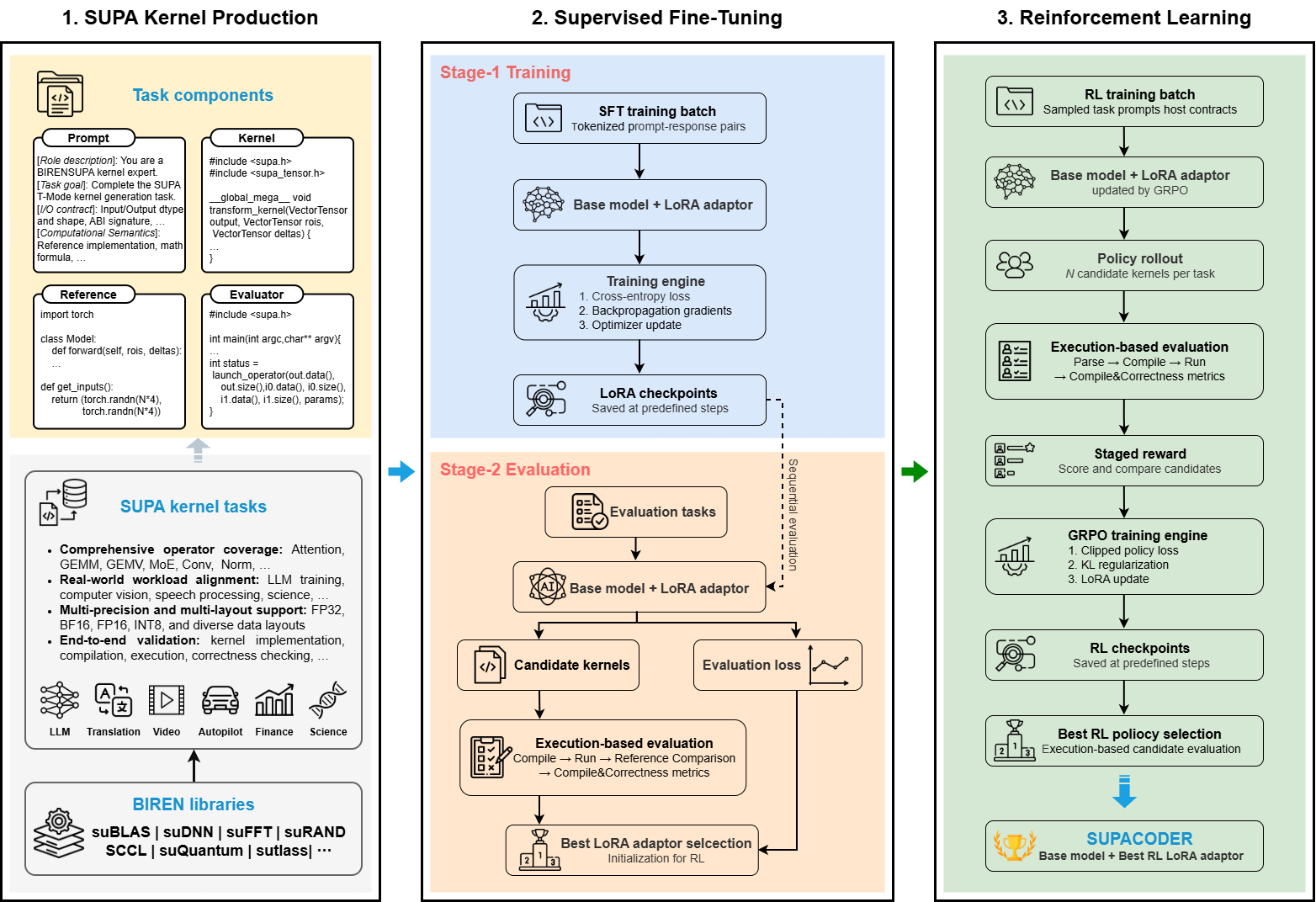}
  \caption{SUPACODER training framework}
  \label{fig:framework}
\end{figure}

\subsection{Task construction and validation}

The T-Mode programming paradigm of SUPA imposes specialized constraints on interfaces, data layouts, and execution behavior. Production-grade SUPA operators are organized into standardized tasks with explicit semantics, fixed interfaces, and a target programming paradigm. Task preparation is carried out through a coordinated procedure involving candidate collection, T-Mode filtering, interface standardization, independent verification, and final admission checks. Before assigning tasks to different subsets, their semantic relationships are examined. Tasks with closely related computational objectives are kept within the same subset, thereby limiting potential information leakage from near-duplicate examples.

Each task package includes a task description, input-output and host-device interface specifications, an independent correctness implementation, and a compilation and execution evaluator. The prompt specifies the operator's functionality, data types, tensor dimensions, and boundary requirements. The evaluator manages hidden test inputs, compilation, execution, and numerical comparison. During generation, the model can access task descriptions and interface specifications, but not hidden tests or evaluator internals.

According to their roles in the training and evaluation process, the tasks are divided into three non-overlapping subsets. The training subset provides the prompts, interface specifications, and reference SUPA kernels used during SFT and RL. A separate checkpoint-evaluation subset supports comparisons among SFT checkpoints by measuring their generation behavior and hardware execution performance. The final-test subset is reserved for evaluating the selected model after the training configuration and RL hyperparameters have been fixed. Semantic similarity is considered when constructing these subsets so that closely related tasks are not distributed across different splits. The benchmark includes several operator categories commonly encountered in neural network workloads, such as Attention, GEMM, MoE, Conv, and Quant.

Each task is tested using a reference implementation and deliberately incorrect variants, including constant outputs, missing computations, boundary errors, and compilation or runtime failures. All incorrect variants must be rejected, while the reference SUPA implementation must pass compilation, execution, and numerical verification. Generated kernels are checked through parsing, compilation, execution, and numerical comparison. Error logs, timeouts, and output differences are recorded to identify formatting, compilation, runtime, and correctness issues.

\subsection{SFT and LoRA update}

The purpose of SFT is to adapt the base model to the programming conventions required by SUPA. Through supervised examples, the model learns the relevant interface specifications, T-Mode coding practices, and common kernel implementation patterns. This stage provides the backend-specific knowledge that is not necessarily available from general-purpose code training. For each example, the model receives a task prompt together with its reference implementation. The original model weights $W \in \mathbb{R}^{d\times k}$ are kept unchanged, and training is restricted to the low-rank LoRA parameters. The adapted weight matrix $W_\theta \in \mathbb{R}^{d\times k}$ is formulated as
\[
  W_{\theta} = W + \frac{\alpha}{r} BA
\]
where $\theta = \{A \in \mathbb{R}^{r\times k},\ B \in \mathbb{R}^{d\times r}\}$ is the set of trainable LoRA parameters, $r$ is the LoRA rank, and $\alpha$ is the scaling coefficient.

Each supervised sample consists of conditional context and a target output. The conditional context includes the system instruction, task description, input-output and interface contract, and control markers inserted by the conversation template. The target output is the standard SUPA kernel for the task, i.e., the assistant response that the model is expected to generate. Let $x_{1:T}$ denote the sequence after conversation templating and tokenization, and let $\mathcal{A}$ denote the token positions of the target kernel within the assistant response. SFT uses an assistant-only causal language-model objective:
\[
  \mathcal{L}_{\mathrm{SFT}}(\theta) = -\frac{1}{|\mathcal{A}|}\sum_{t\in\mathcal{A}} \log \pi_\theta\!\left(x_t \mid x_{<t}\right)
\]
where $T$ is the sequence length, $x_t$ is the $t$-th token, $x_{<t}$ is its preceding context, $\pi_\theta(x_t \mid x_{<t})$ is the conditional probability assigned by the current model, and $\mathcal{L}_{\mathrm{SFT}}(\theta)$ denotes the mean cross-entropy loss computed over the assistant-response tokens. It is worth noting that three disjoint task splits are adopted: training tasks for LoRA parameter updates, checkpoint-evaluation tasks for open-ended generation and hardware validation of candidate checkpoints, and final-test tasks for model assessment after checkpoint selection and RL hyperparameters are fixed.

\subsection{Reward design and GRPO optimization}

\textbf{1) Staged execution rewards.} For a kernel candidate $c$ for a task, the raw scalar reward used in training is
\[
  r(c) = \begin{cases}
    0.05, & p=0 \lor k=0\\
    0.40, & p=k=1,\ e=0\\
    0.55, & p=k=e=1,\ o=0\\
    1.40, & p=k=e=o=1,\ d=0\\
    0, & p=k=e=o=d=1
  \end{cases}
\]
where $p,k,e,o \in \{0,1\}$ denote parsing, compilation, execution, and correctness, respectively. Additionally, the variable $d$ implements the copy penalty, where $d=1$ for candidate kernels identical to the reference implementation and $d=0$ otherwise. The penalty prohibits verbatim copies of the reference code from acquiring positive reward.

This staged reward mapping delivers training signals for format validity, compilability, execution success, and numerical correctness. Candidates failing parsing or compilation are assigned a reward of 0.05. Those passing compilation but failing execution or numerical validation obtain rewards of 0.40 and 0.55, respectively. Correct kernel candidates are awarded 1.40 unless their full source code exactly matches the reference implementation; in that case, a reward of zero is assigned. This rule suppresses verbatim reproduction of the reference source code, while permitting alternative implementations with identical numerical semantics to earn the correctness reward. It is worth noting that no performance bonus is included in the current experiments. The training objective focuses on compilability, execution success, and numerical correctness.

\textbf{2) Group-relative advantage and GRPO objective.} At each update step, $N$ candidates of a training task are independently sampled from the old policy $\pi_{\mathrm{old}}$, producing rewards $r_i = r(c_i),\ i=1,\dots,N$. No independent value model is trained; instead, the baseline is estimated from group-level rewards:
\[
  \bar{r} = \frac{1}{N}\sum_{j=1}^{N} r_j
\]
\[
  \sigma_r = \sqrt{\frac{1}{N}\sum_{j=1}^{N}\left(r_j - \bar{r}\right)^2}
\]
\[
  A_i = \frac{r_i - \bar{r}}{\sigma_r + \varepsilon}
\]
where $\bar{r}$ and $\sigma_r$ are the within-group reward mean and standard deviation, respectively, $A_i$ is the normalized advantage of candidate $i$, and $\varepsilon>0$ is a numerical-stability constant. Note that the task group is skipped if $\sigma_r<\varepsilon$. For the $t$-th output token $c_{i,t}$ of candidate $c_i$, we define
\[
  \rho_{i,t}(\theta) = \frac{\pi_\theta\!\left(c_{i,t} \mid q, c_{i,<t}\right)}{\pi_{\mathrm{old}}\!\left(c_{i,t} \mid q, c_{i,<t}\right)}
\]
where $q$ is the task prompt, $\rho_{i,t}(\theta)$ is the probability ratio between the current and old policies for the token, and $c_{i,<t}$ is the output prefix before token $t$. Then, the task-group policy objective is
\[
  J(\theta) = \frac{1}{N}\sum_{i=1}^{N}\frac{1}{L_i}\sum_{t=1}^{L_i} \ell_{i,t}(\theta) - \beta D_{\mathrm{KL}}\!\left(\pi_\theta \,\|\, \pi_{\mathrm{ref}}\right)
\]
where $L_i$ is the number of valid assistant-output tokens for candidate $i$, $\beta$ is the KL regularization coefficient, and $D_{\mathrm{KL}}$ is the KL divergence between the current and reference policies. Additionally, the clipped surrogate objective for candidate $i$ at token $t$ is
\[
  \ell_{i,t}(\theta) = \min\!\left(\rho_{i,t} A_i,\ \operatorname{clip}\!\left(\rho_{i,t}, 1-\epsilon_{\mathrm{low}}, 1+\epsilon_{\mathrm{up}}\right) A_i\right)
\]
where $\epsilon_{\mathrm{low}}$ and $\epsilon_{\mathrm{up}}$ denote the lower and upper clipping offsets, respectively. For a batch of valid task groups, the batch objective is the mean of the corresponding $J(\theta)$. Before each parameter update, $\pi_{\mathrm{old}}$ is saved and is replaced with the current policy after the update. The reference policy $\pi_{\mathrm{ref}}$ is fixed to $\pi_{\mathrm{SFT}}$, and the optimizer minimizes $-J(\theta)$.

\section{Experiments}

The experiments employ 3680 training tasks, 160 checkpoint-evaluation tasks, and 160 final-test tasks. The three splits are partitioned by semantic similarity to mitigate information leakage from near-duplicate tasks. The task set spans elementwise transformations, reductions, matrix operations, normalization, fused operators, and attention-related patterns. All candidates are assessed across parsing, compilation, execution, and numerical correctness. All training and evaluation are conducted on an 8$\times$BR166M GPU cluster.

\subsection{SFT results}

SFT yields the cold-start policy for RL. Free-generation outcomes from checkpoints at distinct training stages are compared on the checkpoint-evaluation tasks. The RL initialization checkpoint is selected jointly from the checkpoint-evaluation cross-entropy loss and hardware-execution results, balancing generation fit with compilation and numerical correctness. SFT is built upon the open-weight Qwen3.8-27B with LoRA configured at a rank of 8, scaling factor of 8, and dropout of 0.05. Training runs for 10 epochs with a per-device batch size of 1, one gradient-accumulation step, and a maximum sample length of 8192 tokens. A fused AdamW optimizer is utilized with an initial learning rate of $5\times 10^{-5}$, linear learning-rate decay, 100 warm-up steps, zero weight decay, and a gradient-norm clipping threshold of 1.0. Training is conducted using BF16 precision together with gradient checkpointing. At the end of each epoch, the current model state is saved and subjected to evaluation. \textbf{Figure 2} reports the loss behavior throughout training, while the corresponding hardware-based evaluation results are summarized in \textbf{Table 1}.

\begin{figure}[htbp]
  \centering
  \includegraphics[width=0.8\linewidth]{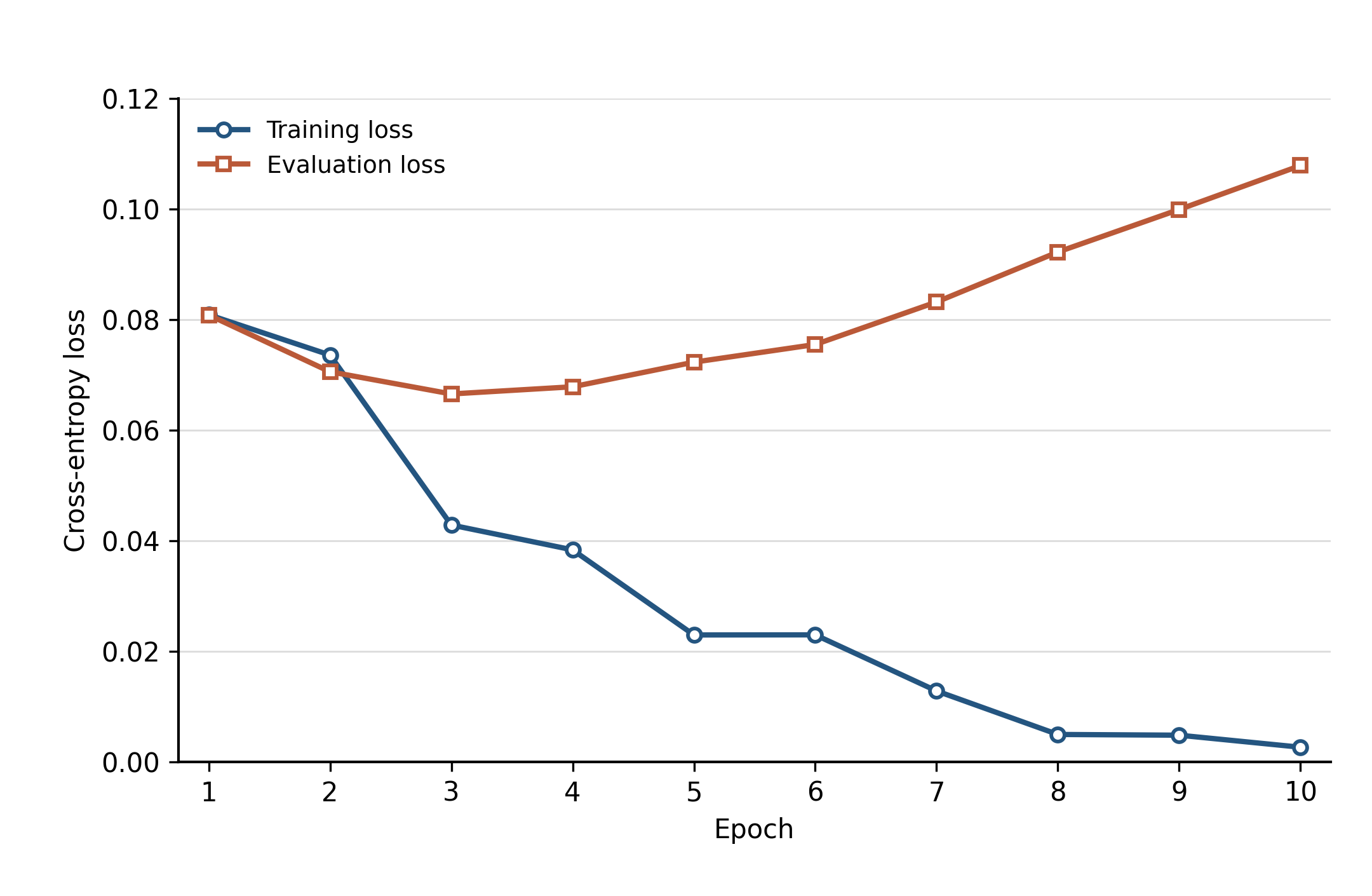}
  \caption{SFT loss curves}
  \label{fig:sft-loss}
\end{figure}

The training curve in \textbf{Figure 2} shows a continuous reduction in the training loss, which decreases from 0.0809 in the first epoch to 0.0026 by the tenth epoch. The checkpoint-evaluation loss follows a different pattern: it reaches its lowest point, 0.0665, at epoch 3, before increasing to 0.1079 at the end of training.

\begin{table}[htbp]
  \centering
  \caption{SFT results on the checkpoint-evaluation tasks}
  \label{tab:sft}
  \begin{tabular}{ccccc}
    \toprule
    Epoch & Comp Pass & Comp Rate & Corr Pass & Corr Rate \\
    \midrule
    1 & 74 & 46.25\% & 33 & 20.63\% \\
    2 & 87 & 54.38\% & 40 & 25.00\% \\
    3 & 100 & 62.50\% & 54 & 33.75\% \\
    4 & 106 & 66.25\% & 44 & 27.50\% \\
    5 & 92 & 57.50\% & 49 & 30.63\% \\
    6 & 103 & 64.38\% & 55 & 34.38\% \\
    7 & 97 & 60.63\% & 49 & 30.63\% \\
    8 & 93 & 58.13\% & 39 & 24.38\% \\
    9 & 80 & 50.00\% & 36 & 22.50\% \\
    10 & 82 & 51.25\% & 37 & 23.13\% \\
    \bottomrule
  \end{tabular}
\end{table}

The results for the 160 checkpoint-evaluation tasks are reported in \textbf{Table 1}. At epoch 3, the model compiles successfully on 62.50\% of the tasks and achieves a correctness rate of 33.75\%. Although the compilation rate peaks at 66.25\% in epoch 4, the correctness rate at that point falls to 27.50\%. Epoch 6 produces a slightly higher correctness rate of 34.38\%, corresponding to only one additional correctly solved task relative to epoch 3, while the evaluation loss continues to increase. Considering both generation quality and hardware validation, epoch 3 is selected as the starting checkpoint for RL, consistent with the selection strategy described in the methodology.

\subsection{RL results}

The RL phase starts from the SFT model obtained after epoch 3. During each optimization step, several candidate kernels are generated for every training task. Their rewards are then compared within the same task group, providing the relative information required for reward normalization and GRPO advantage calculation. This multi-sample training budget is decoupled from the single-candidate protocol adopted for final task-level evaluation, where only one candidate is generated per task with no retry attempts. Baseline systems include vanilla Qwen3.8-27B, Qwen3.8-27B+SFT, SUPACODER (i.e., Qwen3.8-27B+SFT+RL), GPT-6.1-Sol and GLM-5.2. Kernel candidates from all the models are evaluated with the same SUPA toolchain and BIREN GPU evaluator.

Additionally, each GRPO update uses 16 tasks and samples 4 candidates per task. The policy is optimized via AdamW with a learning rate of $1.0\times 10^{-6}$, one policy update per batch, a policy clipping interval of $[0.8, 1.4]$ with $\epsilon_{\mathrm{low}}=0.2$ and $\epsilon_{\mathrm{up}}=0.4$, gradient norm clipped to 1.0, and a KL regularization coefficient of 0.02. Candidate sampling uses temperature 1.0 and top-$p$ 0.95, with maximum prompt and response lengths of 4096 and 8192 tokens, respectively. Numerical correctness is evaluated via $|y-y_{\mathrm{ref}}| \le a_t + r_t|y_{\mathrm{ref}}|$. Here $y$ and $y_{\mathrm{ref}}$ denote matching outputs produced by the candidate kernel and the reference implementation. For task $t$, the absolute tolerance $a_t$ and relative tolerance $r_t$ are generally set to either $0.01$ or $0.001$.

\textbf{Figures 3-5} present Biren GPU execution metrics across 50 RL update steps. As shown in \textbf{Figure 3}, compilation, execution and correctness pass rates improve overall during optimization. The three metrics average 39.69\%, 38.44\%, and 16.56\% over the first 10 update steps and reach 73.75\%, 71.88\%, and 47.34\% over the final 10 steps. The trend in successful execution closely follows the changes observed in compilation success. In addition, among candidates that can be executed, the share satisfying numerical correctness improves from 43.09\% in the initial training period to 65.87\% in the final period.

\begin{figure}[htbp]
  \centering
  \includegraphics[width=0.8\linewidth]{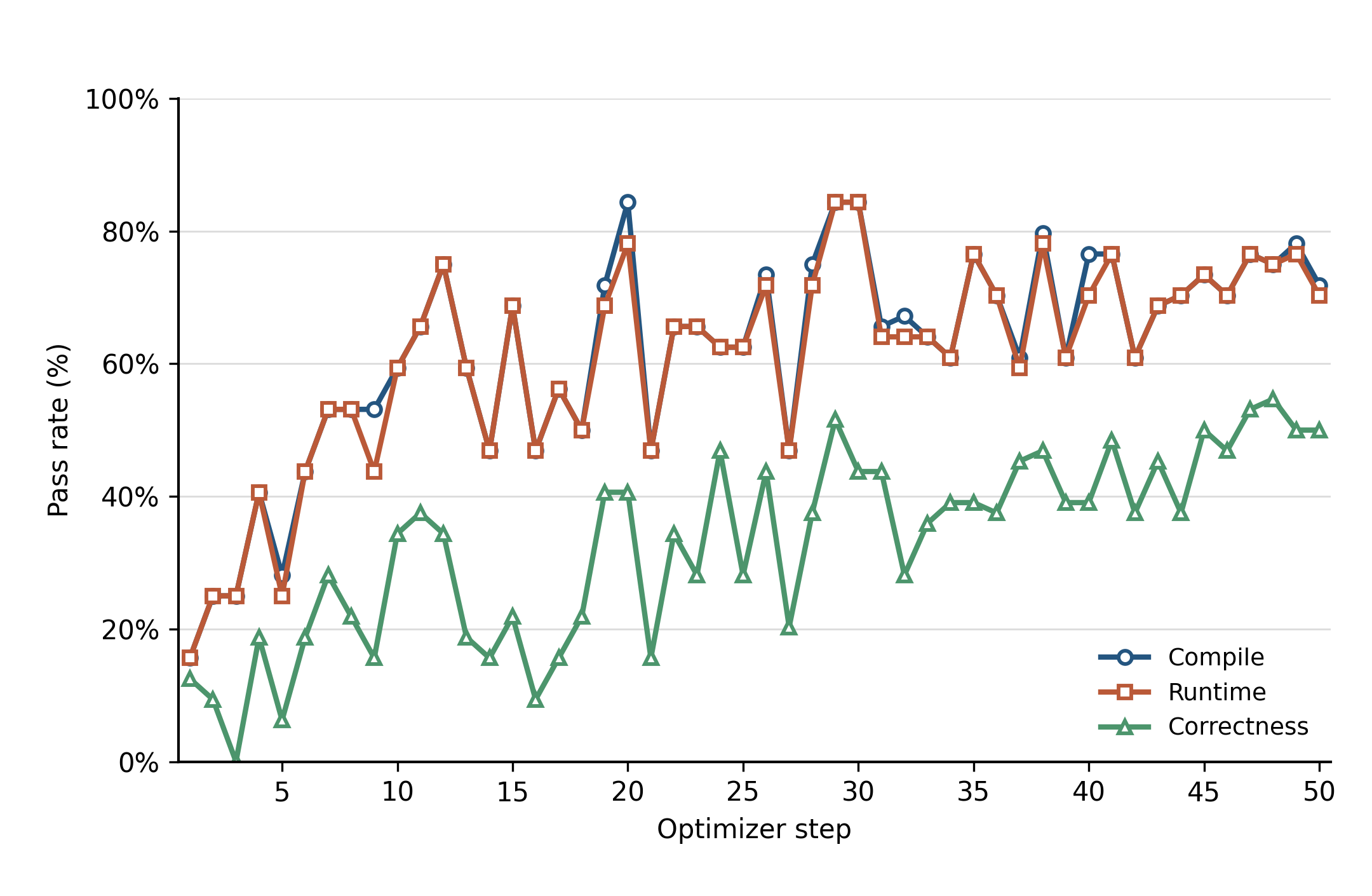}
  \caption{Execution pass rates}
  \label{fig:pass-rates}
\end{figure}

\textbf{Figure 4} presents how the outcomes of generated candidates change throughout optimization. During the first ten update steps, 16.56\% of candidates are classified as invalid, while 43.75\% fail during compilation. By the last ten steps, these proportions have fallen to 7.97\% and 18.28\%, respectively. Over the same period, the share of candidates that produce correct numerical results increases from 16.56\% to 47.34\%. Candidates that do not fall into these categories are associated with runtime failures or numerical mismatches.

\textbf{Figure 5} shows raw rewards taking values in \{0, 0.05, 0.40, 0.55, 1.40\}, with per-step and window-averaged values weighted by candidate count. Mean reward values of 0.3873, 0.5904, 0.7473, 0.7579 and 0.7919 are obtained for every consecutive 10-update-step interval from step 1 to 50. Reward trends correlate with pass-rate trends but are modulated by task difficulty, sampling randomness, copy penalties and timeouts. Final model performance is evaluated in terms of compilation pass rate and numerical correctness on the held-out final-test set.

\begin{figure}[htbp]
  \centering
  \includegraphics[width=0.8\linewidth]{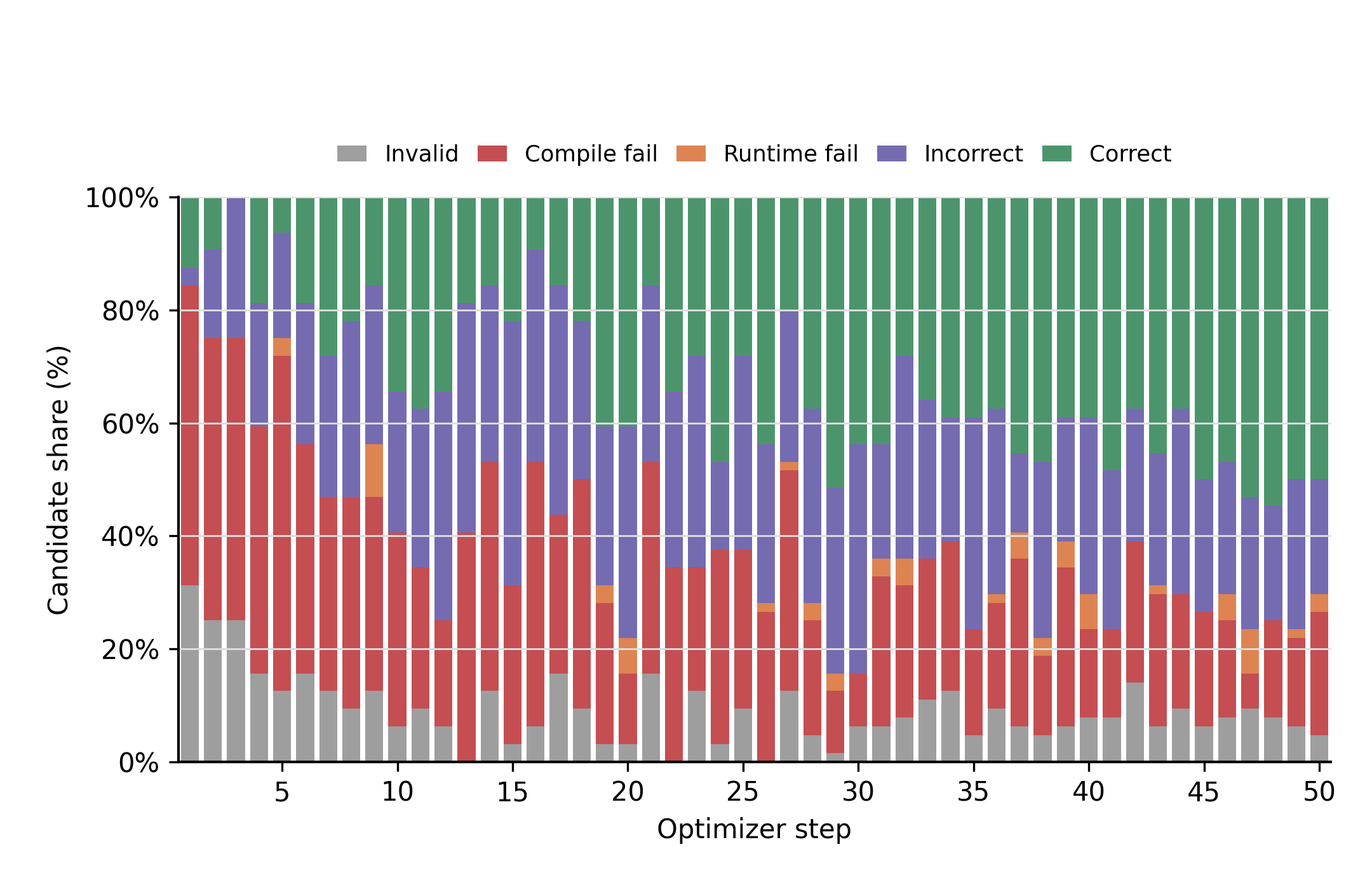}
  \caption{Candidate outcome composition}
  \label{fig:outcomes}
\end{figure}

\begin{figure}[htbp]
  \centering
  \includegraphics[width=0.8\linewidth]{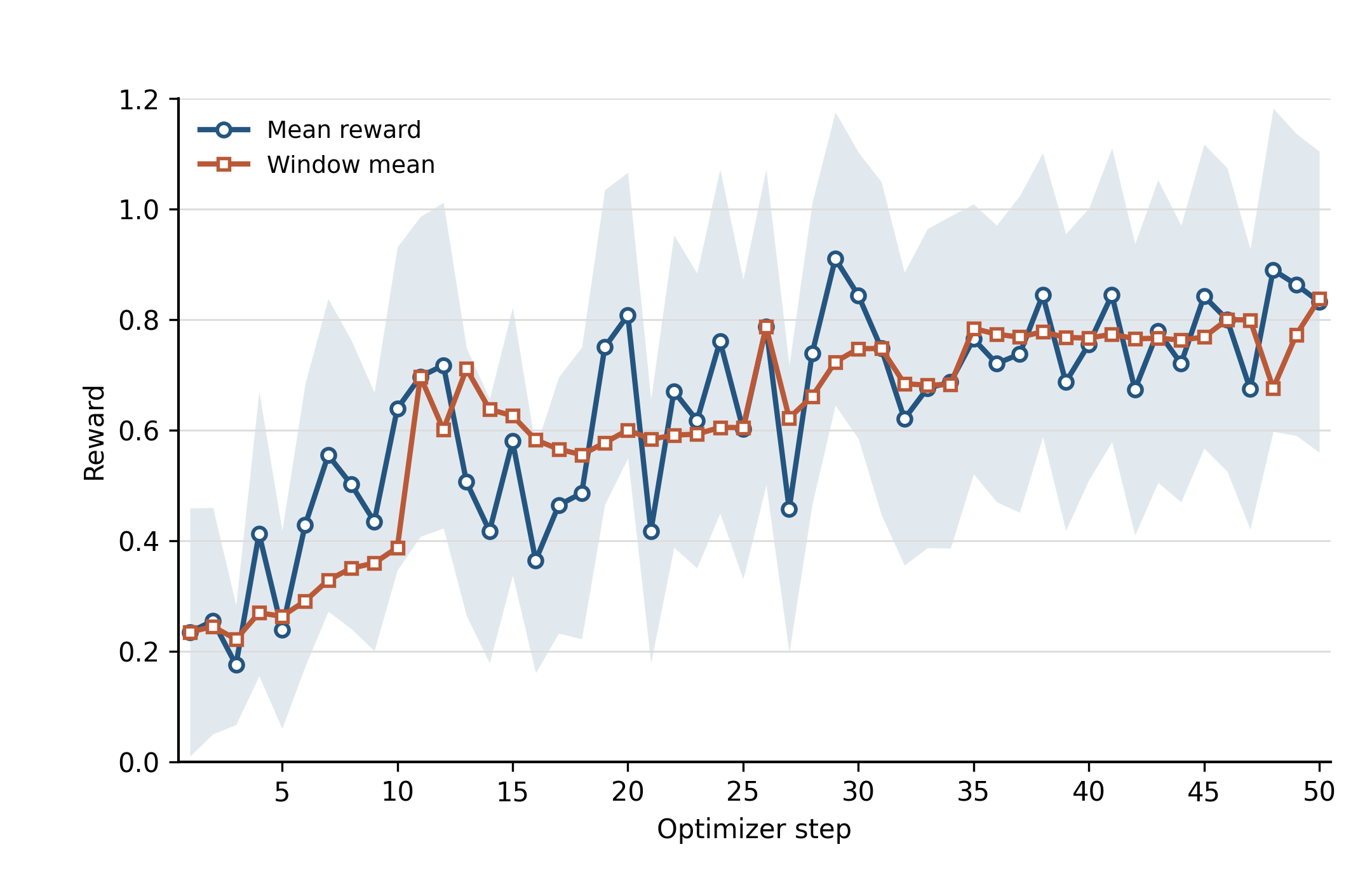}
  \caption{Execution-reward curves}
  \label{fig:reward-curves}
\end{figure}

The compilation and numerical correctness results obtained by different models on the final-test tasks are listed in \textbf{Table 2}. Every model is assessed independently using the same held-out test set. The Qwen3.8-27B + SFT entry refers to the epoch-3 checkpoint evaluated on this set, while \textbf{Table 1} lists checkpoint results on the 160 checkpoint-evaluation tasks. GPT-6.1-Sol attains compilation and correctness rates of 41.88\% and 17.50\%; GLM-5.2 reaches 32.50\% and 10.63\%. The vanilla Qwen3.8-27B only achieves a 20.63\% compilation rate and 5.00\% correctness rate. After SFT, the compilation rate is elevated to 63.75\% (a 43.12 percentage-point gain over the base model), and the correctness rate to 36.25\% (a 31.25 percentage-point improvement). Incorporation of execution-feedback RL further increases the compilation rate to 74.38\%, an extra 10.63 percentage points above the SFT baseline, and the correctness rate to 46.25\%, an additional 10.00 percentage-point gain.

\begin{table}[htbp]
  \centering
  \caption{Model results on the final-test tasks}
  \label{tab:final}
  \begin{tabular}{lcccc}
    \toprule
    Model & Comp Pass & Comp Rate & Corr Pass & Corr Rate \\
    \midrule
    GPT-6.1-Sol & 67 & 41.88\% & 28 & 17.50\% \\
    GLM-5.2 & 52 & 32.50\% & 17 & 10.63\% \\
    Qwen3.8-27B & 33 & 20.63\% & 8 & 5.00\% \\
    Qwen3.8-27B+SFT & 102 & 63.75\% & 58 & 36.25\% \\
    SUPACODER & 119 & 74.38\% & 74 & 46.25\% \\
    \bottomrule
  \end{tabular}
\end{table}

\section{Conclusion}

In this work, SUPACODER is presented as an execution-feedback training framework for BIRENSUPA kernel tasks covering Attention, GEMM, MoE, Conv, and Quant operators. On the 160 final-test tasks, SUPACODER attains a 74.38\% compilation rate and a 46.25\% correctness rate, outperforming GPT-6.1-Sol (41.88\%, 17.50\%) and GLM-5.2 (32.50\%, 10.63\%). Relative to Qwen3.8-27B + SFT, SUPACODER improves compilation by 10.63 percentage points and correctness by 10.00 percentage points. The results demonstrate that SFT transfers SUPA kernel interfaces and implementation patterns, while Biren GPU execution feedback raises the proportion of candidates passing runtime and numerical validation. Our current assessment emphasizes whether generated SUPA kernels can be compiled successfully and produce numerically correct outputs. Further work will investigate performance-oriented evaluation by developing dependable optimization baselines and incorporating execution-speed rewards. We also plan to improve the model's ability to transfer learned kernel-generation strategies across different operator categories.

\end{document}